\documentclass[conference]{IEEEtran}
\IEEEoverridecommandlockouts

\usepackage{cite}
\usepackage{amsmath,amssymb,amsfonts}
\usepackage{graphicx}
\usepackage{textcomp}
\usepackage{xcolor}
\usepackage{booktabs}
\usepackage{array}
\usepackage{tikz}
\usetikzlibrary{positioning,arrows.meta,fit,backgrounds,calc}
\usepackage[hidelinks]{hyperref}
\usepackage[capitalize,nameinlink]{cleveref}
\crefname{section}{Sec.}{Secs.}
\Crefname{section}{Section}{Sections}
\crefname{equation}{Eq.}{Eqs.}
\crefname{figure}{Fig.}{Figs.}
\crefname{table}{Table}{Tables}
\crefname{appendix}{App.}{Apps.}
\Crefname{appendix}{Appendix}{Appendices}

\usepackage{xspace}
\makeatletter
\DeclareRobustCommand\onedot{\futurelet\@let@token\@onedot}
\def\@onedot{\ifx\@let@token.\else.\null\fi\xspace}

\makeatother

\newcommand{\method}{SplatSound}

\begin{document}

\title{SplatSound: Synchronized Audio-Visual Scenes\\
with 3D Gaussian Splatting}

\author{
\IEEEauthorblockN{Ellie L. Zhang$^*$}
 \IEEEauthorblockA{
\textit{IntelliSky}\\
McLean, USA \\
elzhang@intellisky.org}
 \and
\IEEEauthorblockN{Callie C. Liao$^*$}
 \IEEEauthorblockA{ \textit{Stanford University}\\
Stanford, USA \\
ccliao@cs.stanford.edu}
\and
 \IEEEauthorblockN{Duoduo Liao}
 \IEEEauthorblockA{
 \textit{George Mason University}\\
Fairfax, USA \\
dliao2@gmu.edu}
}

\maketitle

%%% -------------------------------------
\makeatletter
\renewcommand{\footnoterule}{%
  \kern -2pt
  \hrule width 0.3\columnwidth height 0.4pt
  \kern 3pt
}
\makeatother

% Equal contribution (*)
\def\thefootnote{*}
\footnotetext{Equal contribution.}
%%% -------------------------------------

\maketitle

\begin{abstract} 

3D Gaussian Splatting (3DGS) reconstructs photorealistic scenes from ordinary video but does not provide spatial audio. Rendering  moving sound sources in reconstructed environments requires synchronized audio-visual motion, Doppler shifts, spatial cues, and geometry-dependent sound propagation. Existing methods have relied on methods such as learned acoustic representations, mesh-based approaches, and spatial audio generation in Gaussian scenes, but have not directly used reconstructed Gaussian splats as acoustic geometry for path-based sound propagation to a freely-positioned listener. We present SplatSound, an automated video-to-audio-visual pipeline that transforms a single video captured by a phone, drone, or camera into synchronized first-person and observer-view videos with binaural audio of moving sound sources. The system derives acoustic geometry directly from Gaussian splats without requiring scene-specific audio recordings or manual acoustic modeling. A pilot evaluation on a synthetic scene and a phone-captured park scene assesses analytical accuracy, acoustic occlusion, audio-visual consistency, and computational performance. Rendered Doppler shifts closely match analytical predictions, with a median error of at most 0.1 cents. A visually opaque canopy produces 0.5–1.4 dB of attenuation, compared with approximately 20 dB behind a solid wall. Visual and acoustic occlusion agree in 92 of 98 frames, and new source trajectories render in seconds on a laptop CPU. These results demonstrate the feasibility of directly reusing video-reconstructed Gaussian splats as acoustic geometry for the automated generation of immersive audio-visual content.

\end{abstract}


\begin{figure}[t]
\centering
\includegraphics[width=\linewidth]{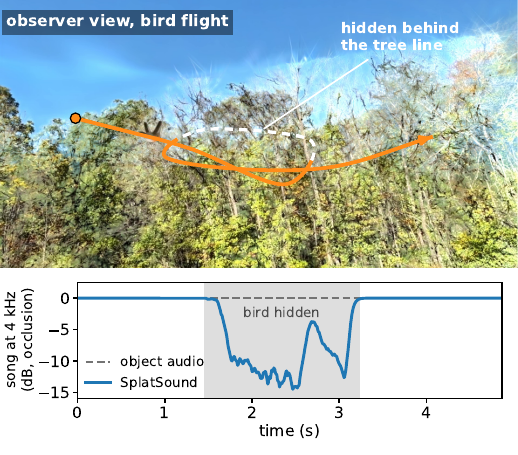}
\caption{A singing bird in a 3DGS scene reconstructed from a smartphone video. The same Gaussians render the scene and determine sound attenuation. Top: Static observer view showing the source trajectory (orange), with white dashed segments marking visual occlusion by the tree line. Bottom: Attenuation of the bird's song at 4~kHz. As the bird passes behind the tree line, \method{} attenuates its sound by up to 14.5~dB, consistent with visual occlusion, whereas object-based audio applies no attenuation.}
\label{fig:teaser}
\end{figure}

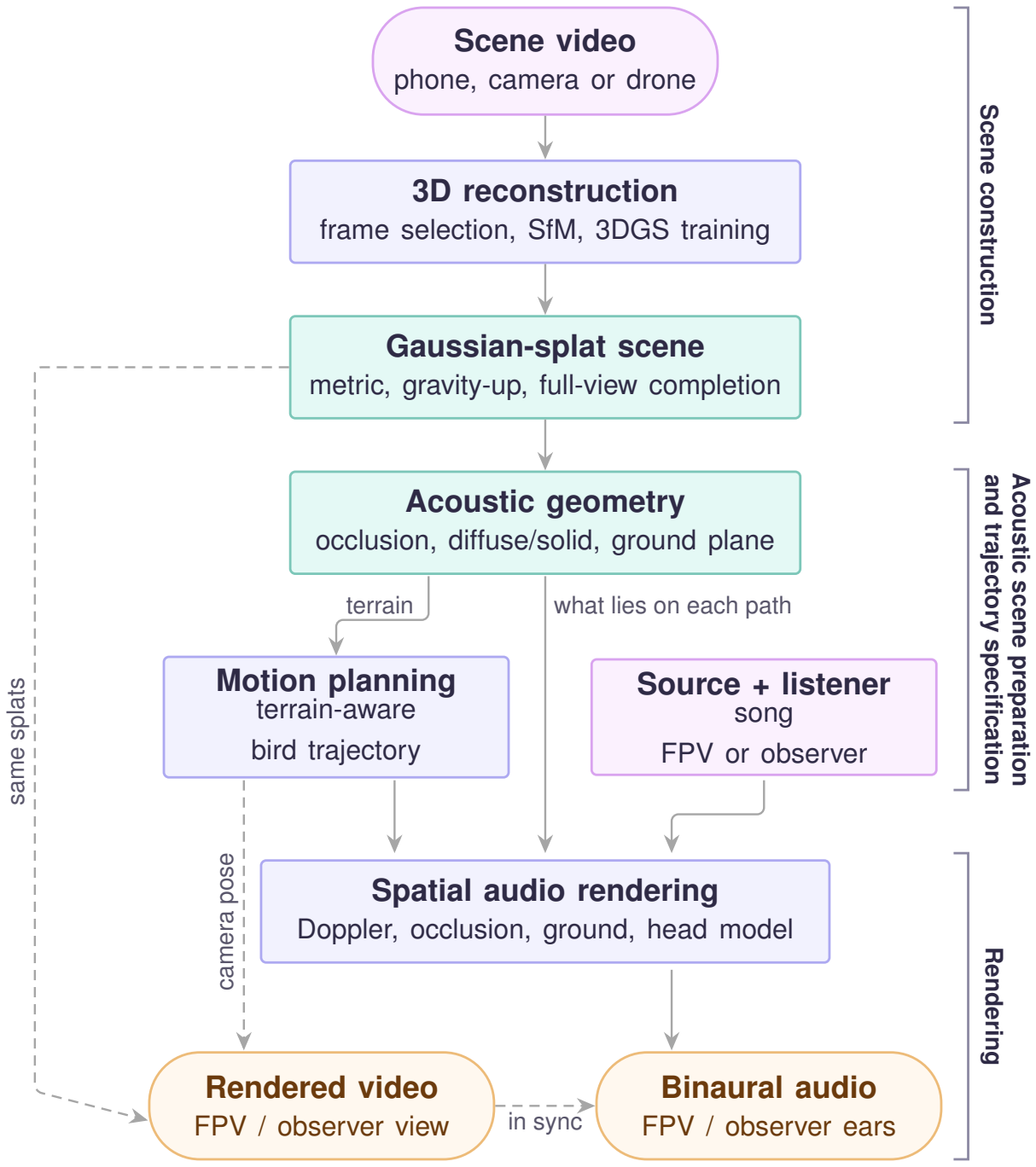
\begin{figure}[t]
\centering
\resizebox{0.99\linewidth}{!}{% SplatSound framework, vertical flowchart (style of 4D_gsplat_framework.pdf), single column.
% Pills: input (pink) and outputs (orange); lavender: processing; teal: splat scene and the
% acoustic geometry derived from it; magenta: user choices. Numbers = components 1--8 named in Sec. III-A.
% Light palette: pale fills, soft borders, gray arrows.
\definecolor{fwgray}{HTML}{A6A6A6}
\definecolor{fwink}{HTML}{2E2A45}
\definecolor{fwnum}{HTML}{8C89A3}
\definecolor{inFill}{HTML}{FBF1FE}\definecolor{inDraw}{HTML}{D9A3EF}
\definecolor{prFill}{HTML}{F2F2FE}\definecolor{prDraw}{HTML}{ADA9F1}
\definecolor{scFill}{HTML}{E4F9F5}\definecolor{scDraw}{HTML}{7CC7B9}
\definecolor{outFill}{HTML}{FFF8EF}\definecolor{outDraw}{HTML}{EDBB78}\definecolor{outInk}{HTML}{6B3A0C}
\begin{tikzpicture}[
    font=\sffamily,
    base/.style={draw, line width=0.7pt, align=center, inner sep=3.5pt, text=fwink,
                 minimum height=10.5mm},
    proc/.style={base, fill=prFill, draw=prDraw, rounded corners=1.5pt, text width=50mm},
    scene/.style={base, fill=scFill, draw=scDraw, rounded corners=1.5pt, text width=50mm},
    user/.style={base, fill=inFill, draw=inDraw, rounded corners=1.5pt, text width=33mm},
    pill/.style={base, rounded corners=5.2mm, minimum height=11mm, text width=33mm},
    inp/.style={pill, fill=inFill, draw=inDraw},
    outp/.style={pill, fill=outFill, draw=outDraw, text=outInk},
    num/.style={circle, fill=fwnum, text=white, font=\sffamily\bfseries\tiny, inner sep=0.6pt,
                minimum size=3.4mm},
    arr/.style={-{Stealth[length=1.9mm, width=1.6mm]}, line width=0.6pt, fwgray, rounded corners=2pt},
    darr/.style={arr, dashed, dash pattern=on 3pt off 2pt},
    lab/.style={font=\sffamily\scriptsize, text=fwink!80, inner sep=1.5pt},
]
\newcommand{\ttl}[1]{{\bfseries\small #1}\\[-1pt]}
\newcommand{\sub}[1]{{\footnotesize #1}}
% main column
\node[inp]   (c1) at (4.3, 0)     {\ttl{Scene video}\sub{phone, camera or drone}};
\node[proc]  (c2) at (4.3, -1.55) {\ttl{3D reconstruction}\sub{frame selection, SfM, 3DGS training}};
\node[scene] (c3) at (4.3, -3.15) {\ttl{Gaussian-splat scene}\sub{metric, gravity-up, full-view completion}};
\node[scene] (c4) at (4.3, -4.75) {\ttl{Acoustic geometry}\sub{occlusion, diffuse/solid, ground plane}};
% branches
\node[proc, text width=33mm] (c5) at (2.15, -6.75) {\ttl{Motion planning}\sub{terrain-aware\\bird trajectory}};
\node[user]  (c6) at (6.55, -6.75) {\ttl{Source + listener}\sub{song\\FPV or observer}};
\node[proc, text width=56mm] (c7) at (4.3, -8.75) {\ttl{Spatial audio rendering}\sub{Doppler, occlusion, ground, head model}};
% outputs
\node[outp]  (v)  at (2.0, -10.75) {\ttl{Rendered video}\sub{FPV / observer view}};
\node[outp]  (a)  at (6.6, -10.75) {\ttl{Binaural audio}\sub{FPV / observer ears}};
% main flow
\draw[arr] (c1) -- (c2);
\draw[arr] (c2) -- (c3);
\draw[arr] (c3) -- (c4);
\draw[arr] (3.1, -5.3) |- (2.15, -5.75) -- (c5.north);
\node[lab, anchor=south] at (2.6, -5.75) {terrain};
\draw[arr] (4.3, -5.3) -- (4.3, -8.15);
\node[lab, anchor=west] at (4.33, -5.62) {what lies on each path};
\draw[arr] (2.75, -7.4) -- (2.75, -8.15);
\draw[arr] (6.55, -7.4) |- (5.6, -7.75) -- (5.6, -8.15);
\draw[arr] (5.6, -9.35) -- (5.6, -10.18);
% picture side: the same splats, rendered from the listener's camera
\draw[darr] (c3.west) -| (-0.95, -10.6) -- ([yshift=-1.5mm]v.west);
\node[lab, rotate=90, anchor=south] at (-0.95, -7.0) {same splats};
\draw[darr] (1.2, -7.4) -- (1.2, -10.18);
\node[lab, rotate=90, anchor=south] at (1.2, -8.85) {camera pose};
\draw[darr] (v.east) -- node[lab, below] {in sync} (a.west);
% stages (right side): bracket + rotated label. #1 top y, #2 bottom y, #3 name
\newcommand{\stage}[3]{%
  \draw[fwnum, line width=0.7pt] (8.5, #1) -- (8.65, #1) -- (8.65, #2) -- (8.5, #2);
  \path (8.7, #1) -- node[rotate=-90, anchor=south, align=center, inner sep=2pt,
        font=\sffamily\scriptsize\bfseries, text=fwink] {#3} (8.7, #2);}
\stage{0.55}{-3.72}{Scene construction}
\stage{-4.2}{-7.5}{Acoustic scene preparation\\and trajectory specification}
\stage{-8.15}{-11.3}{Rendering}
\end{tikzpicture}}
\caption{Architecture of \method{}. Eight components transform a scene video into synchronized FPV and observer-view videos with binaural audio for a moving source. The same Gaussian splats provide acoustic geometry and visual rendering, ensuring consistent geometry and timing across modalities.}
\label{fig:framework}
\end{figure}

% System walkthrough on the park example: video -> reconstruction + flight -> full-view completion -> rendered views -> binaural audio. 

\begin{figure*}[t]
\centering
\resizebox{\textwidth}{!}{%
\begin{tikzpicture}[
    font=\sffamily,
    ttl/.style={font=\sffamily\bfseries\small, text=black!85, anchor=south, inner sep=1pt},
    tag/.style={font=\sffamily\scriptsize\bfseries, text=white, fill=black!65, fill opacity=0.8,
                text opacity=1, inner sep=1.5pt, anchor=north west},
    arr/.style={-{Stealth[length=2.4mm, width=2mm]}, line width=1.1pt, black!45},
]
\def\H{3.6cm}
\node[inner sep=0] (a) {\includegraphics[height=\H]{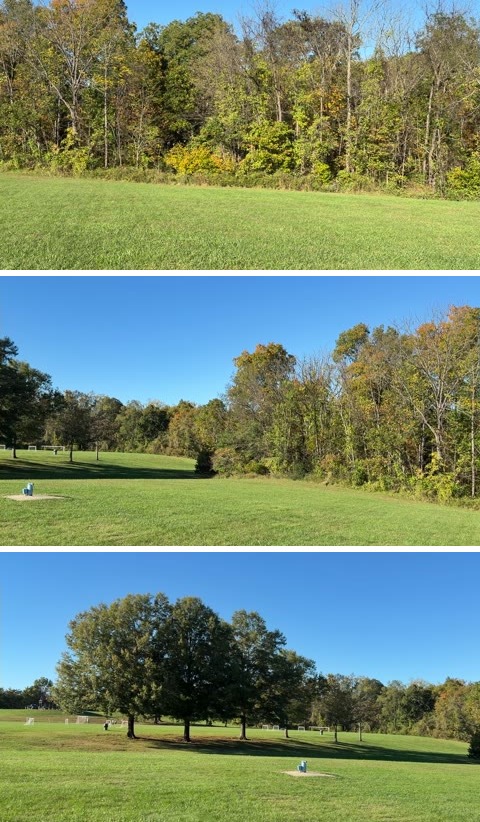}};
\node[inner sep=0, right=7mm of a] (b) {\includegraphics[height=\H]{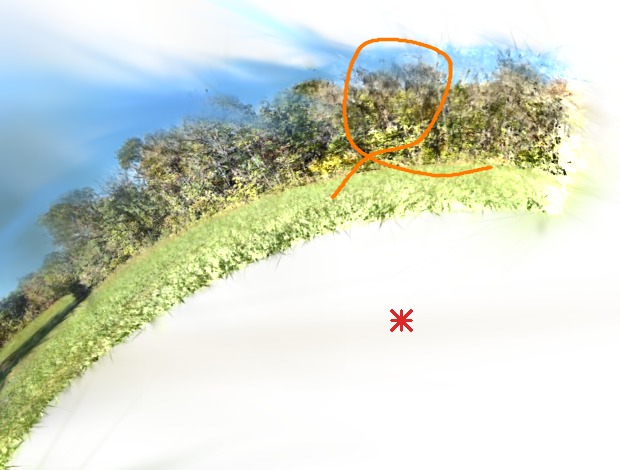}};
\node[inner sep=0, right=7mm of b] (c) {\includegraphics[height=\H]{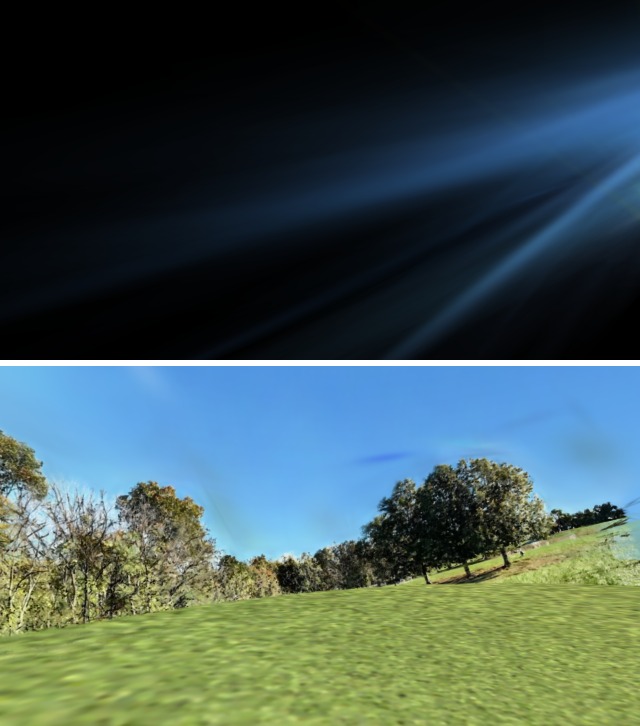}};
\node[inner sep=0, right=7mm of c] (d) {\includegraphics[height=\H]{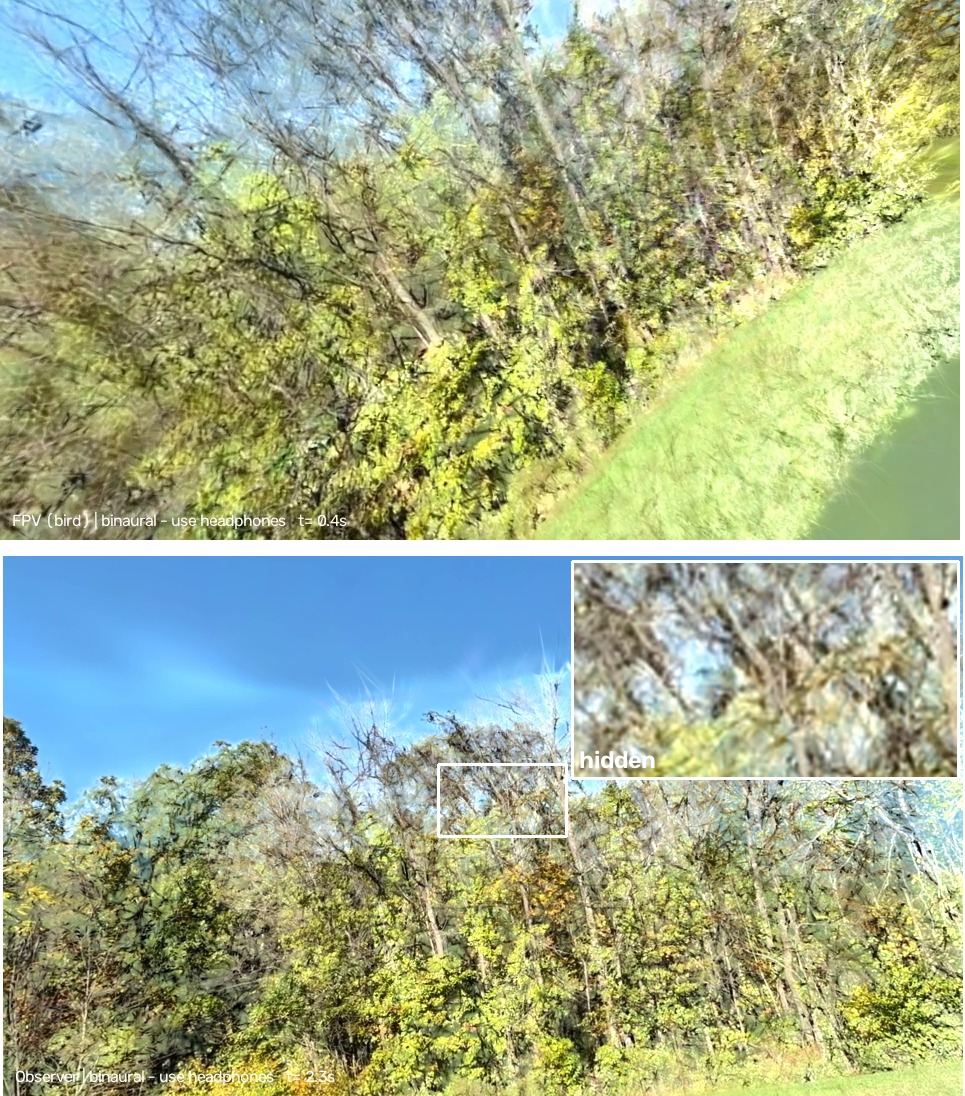}};
\node[inner sep=0, right=7mm of d] (e) {\includegraphics[width=5.4cm]{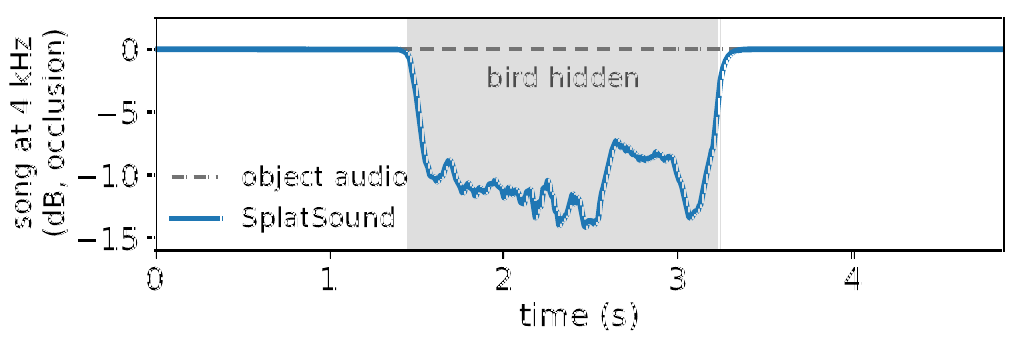}};
% titles
\node[ttl] at ([yshift=1.5mm]a.north) {(a) Phone video};
\node[ttl] at ([yshift=1.5mm]b.north) {(b) 3DGS scene and flight};
\node[ttl] at ([yshift=1.5mm]c.north) {(c) Full-view completion};
\node[ttl] at ([yshift=1.5mm]d.north) {(d) Rendered views};
\node[ttl] at ([yshift=1.5mm]e.north |- d.north) {(e) Binaural audio};
% tags inside the panels
\node[tag] at ([shift={(1mm,-1mm)}]c.north west) {uncaptured};
\node[tag] at ([shift={(1mm,-1mm)}]c.west) {completed};
\node[tag] at ([shift={(1mm,-1mm)}]d.north west) {FPV};
\node[tag] at ([shift={(1mm,-1mm)}]d.west) {observer};
% arrows
\draw[arr] (a.east) -- (b.west);
\draw[arr] (b.east) -- (c.west);
\draw[arr] (c.east) -- (d.west);
\draw[arr] (d.east) -- (e.west);
\end{tikzpicture}}
\caption{System walkthrough on the park example. (a)~Phone video (start, middle, and end of pan). (b)~Aligned 3DGS reconstruction with the planned flight (orange) passing behind the tree line and observer (red). (c)~Uncaptured views before (top) and after (bottom) visual completion. (d)~Rendered FPV and observer views, with the bird occluded in the latter. (e)~Binaural audio attenuates the bird's song during visual occlusion, unlike object-based audio.}
\label{fig:walkthrough}
\end{figure*}

\section{Introduction}
\label{sec:intro}

Immersive video and augmented reality require realistic three-dimensional (3D) environments and spatial audio that accommodate moving sound sources and listeners. 3D Gaussian Splatting (3DGS)~\cite{kerbl2023gaussian} efficiently reconstructs such environments from ordinary video with extensions to drone imagery~\cite{tang2025dronesplat}, but produces silent scenes. Incorporating a moving source, such as a singing bird in flight, requires synchronized audio-visual motion, motion-dependent spatial cues and Doppler shifts, and sound propagation through the surrounding geometry, including occlusion. These cues contribute to perceptual realism, as listening experiments have shown that Doppler shifts with appropriate amplitude envelopes and binaural presentation improve the plausibility of moving sound sources in virtual environments~\cite{smith2002doppler}.

Existing approaches to audio for reconstructed and generated scenes address different aspects of this problem. Neural and Gaussian-based methods learn scene acoustics from recorded or simulated audio data~\cite{luo2022naf,bhosale2024avgs,chen2024avcloud}. Mesh-based approaches simulate propagation using reconstructed geometry and assigned material properties~\cite{liang2025piavas}. Recent systems generate spatial audio in Gaussian or generated 3D scenes~\cite{yoshida2026scene2sound,jin2026sonoworld}, or support moving sources and listeners through physics-based simulation or learned spatial audio generation~\cite{xie2026sonic4d,luo2026dynfoa}. However, none directly reuses the rendering Gaussians as acoustic geometry for explicit, path-based propagation from moving sources to freely positioned listeners. This integration presents several challenges:  1) acoustic simulation typically relies on separately constructed geometry and material properties, and 2) independently derived visual and acoustic representations can produce inconsistent occlusions.

To address these challenges, we introduce \method{}, an automated pipeline that transforms a single video, captured by a phone, drone, or camera, into a metrically grounded 4D audio-visual scene through Gaussian splatting with synchronized First-Person View (FPV) and observer-view videos as well as binaural audio (\cref{fig:teaser,fig:framework,fig:walkthrough}). The system is consisted of three stages: \emph{scene construction}, \emph{acoustic scene preparation and trajectory specification}, and \emph{rendering}, the latter of which generates binaural audio and synchronized videos based on specified trajectories and poses. The system uses acoustic geometry derived directly from reconstructed splats and requires no scene-specific audio recordings, learned audio representations, or manual acoustic modeling. The resulting scene can be reused to render new sound sources, trajectories, and listener configurations without repeating scene reconstruction.

In this pilot study, evaluation protocols include analytical analysis, component validation, baseline comparisons, ablation study, audio-visual consistency, and computational efficiency. Experimental results show that the renderer closely matches the analytical references for Doppler shifts, ground reflection, and interaural cues. The system produces 0.5--1.4~dB of attenuation behind a visually opaque canopy and approximately 20 dB behind a solid wall. Visual and acoustic classifications agree in 92 of 98 frames for two observer trajectories, and new source trajectories can be rendered in seconds on a laptop CPU. These results demonstrate that the use of video-reconstructed Gaussian splats as acoustic geometry for immersive audio-visual content generation is feasible.

The main contributions of this work are as follows:
\begin{itemize}
\setlength{\itemsep}{1pt}\setlength{\parskip}{0pt}
    \item \emph{An end-to-end system} of eight modular components that generates synchronized FPV and observer-view videos with binaural audio from a single scene video, reusing the reconstruction for new sources, trajectories, and listeners.
  \item \emph{Acoustic modeling} that classifies Gaussian splats into diffuse and solid matter to estimate path-dependent sound attenuation independently of visual opacity.
  \item \emph{A comprehensive evaluation} covering analytical validation, baseline comparisons, ablations, audio-visual consistency, and rendering performance.
\end{itemize}

\section{Related Work}
\label{sec:related}

\subsection{Gaussian Splatting}
3DGS~\cite{kerbl2023gaussian} represents scenes as collections of anisotropic Gaussians and renders them through alpha compositing, an approximation to volume rendering~\cite{max1995optical}. Subsequent work has explored surface reconstruction~\cite{huang2024twodgs,guedon2024sugar} and reconstruction from in-the-wild drone imagery~\cite{tang2025dronesplat}. Gaussian ray tracing ~\cite{moenne2024gaussianraytracing} evaluates each Gaussian at its maximum-density point along a ray, whereas Gaussian density is integrated in volumetric approaches~\cite{condor2024dontsplat}. These formulations can yield substantially different results for thin, nearly planar Gaussians~\cite{celarek2025accuratevolumetric}. In contrast, \method{} uses the rendering Gaussians directly as acoustic geometry, without requiring mesh extraction or additional measurements.

\subsection{Audio for Reconstructed and Generated Scenes}
Neural Acoustic Fields (NAF)~\cite{luo2022naf} learn mappings from emitter--listener positions to acoustic impulse responses. Gaussian-based methods, including AV-GS~\cite{bhosale2024avgs} and AV-Cloud~\cite{chen2024avcloud}, learn scene representations for viewpoint-conditioned spatial audio synthesis from audio-visual data. These approaches primarily model scene acoustics or viewpoint-dependent spatialization rather than explicitly rendering moving-source propagation with time-varying delays. $\pi$-AVAS~\cite{liang2025piavas} simulates propagation over a Poisson mesh reconstructed from images using default material coefficients to then refine the simulated audio with a learned model. Scene2Sound~\cite{yoshida2026scene2sound} and SonoWorld~\cite{jin2026sonoworld} generate spatial audio for Gaussian-reconstructed or generated scenes using semantically grounded sound sources, but do not explicitly model geometry-dependent acoustic occlusion and reflection. Sonic4D~\cite{xie2026sonic4d} supports moving sources and listeners in generated 4D scenes through physics-based room impulse response simulation, but does not directly derive acoustic propagation geometry from the reconstructed scene.

\subsection{Acoustic Propagation Models}
Analytical models describe outdoor sound attenuation due to foliage~\cite{iso9613part2} and barriers~\cite{maekawa1968noise}, binaural localization using spherical-head approximations~\cite{brown1998structural}, and Doppler effects through time-varying delay lines~\cite{smith2002doppler}. Applying these models to reconstructed scenes requires geometric and acoustic properties, typically provided by manually annotated meshes. In contrast, \method{} derives acoustic geometry directly from the rendering Gaussians, avoiding a separate mesh representation.

\section{System Architecture}
\label{sec:system}

\subsection{Requirements and Architecture Overview}
\label{sec:arch}

\method{} is designed around four requirements: (1) a single video of a static scene and one known length are sufficient for scene reconstruction and metric scaling; (2) no scene-specific audio recordings or learned audio representations are required; (3) the same Gaussian splats provide the geometric basis for visual visibility and acoustic attenuation estimation; and (4) source trajectories, audio, and rendered videos share a common metric coordinate system and timeline.

\Cref{fig:framework} illustrates the system's eight components, while \cref{fig:walkthrough} traces the park example through the pipeline. The system comprises three stages: (i) \emph{scene construction}, which reconstructs, aligns, and metrically scales the scene; (ii) \emph{acoustic scene preparation and trajectory specification}, which derives acoustic geometry from the Gaussian splats and defines source trajectories and listener poses; and (iii) \emph{rendering}, which generates binaural audio and synchronized videos along the specified trajectories and poses.

\subsection{Scene Construction}
\label{sec:scene}

The input is a video of a static scene captured using a phone, drone, or other camera. The video must provide sufficient camera translation to establish parallax and include the ground within its field of view. Structure from Motion (SfM) estimates camera poses and sparse 3D points, which are used to initialize a 3D Gaussian Splatting (3DGS) reconstruction. The reconstructed scene is then aligned with gravity by fitting a ground plane to the SfM points and scaled to metric units using a known reference length.

Since handheld captures rarely provide complete $360^\circ$ coverage (\cref{fig:walkthrough}c), the system extends the rendered environment with a sky sphere and ground and tree-line splats sampled from the captured scene. These completion elements are used exclusively for visual rendering and excluded from acoustic queries.

%%%%%%%%%%%%%%%%%%%%%%%%%%%%%%%%%%%%%%%
\begin{figure*}[t]
\centering
\includegraphics[width=0.8\textwidth]{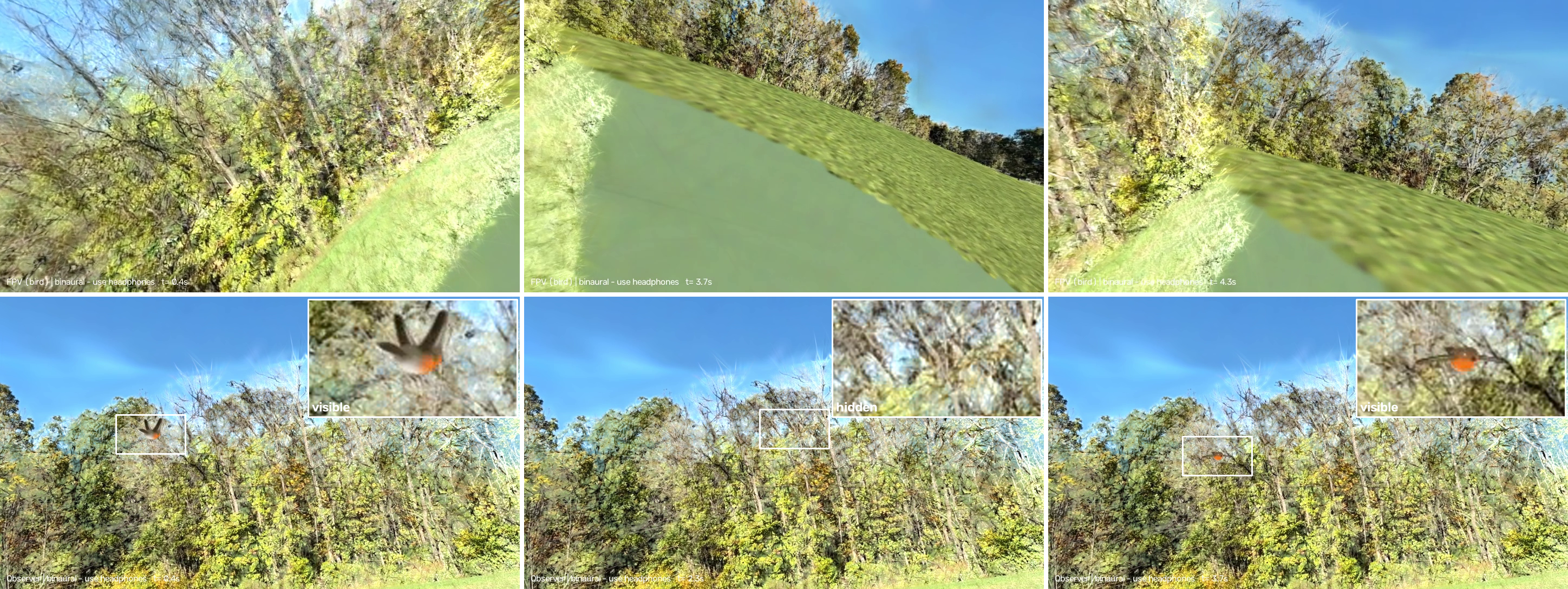}
\caption{Park scene renderings. Top: source FPV at $t=0.4$, 3.7, and 4.3~s, with completed sky, lawn, and tree line. Bottom: static observer views at $t=0.4$, 2.3, and 3.7~s, showing the source visible, occluded, and visible again. The insets are $3\times$ magnified views.}
\label{fig:frames}
\end{figure*}
%%%%%%%%%%%%%%%%%%%%%%%%%%%%%%%%%%%%%%%

\subsection{Acoustic Geometry from Gaussians}
\label{sec:acoustic}

Rather than explicitly modeling object-level sound interactions, the acoustic geometry module derives geometric cues from Gaussian splats to estimate attenuation along each source--listener path using an empirical model.

The Gaussian splats do not carry material labels, so porous matter (e.g., leaves) and solid surfaces (e.g., walls) cannot be distinguished from individual splat properties. The system captures spatial distribution structure by accumulating splat opacity in a voxel grid and smoothing the resulting density field, classifying each target point as air, diffuse, or solid by density. 
For each source--listener path, the system computes two quantities: the camera transmittance through solid splats, evaluated along a ray from a 3DGS camera at the listener~\cite{moenne2024gaussianraytracing}, and the path length through diffuse matter. These quantities determine the insertion loss, the attenuation in dB caused by an obstacle on the path that is relative to the free path, independently for each octave band.

This approach incorporates visual scene geometry into the acoustic simulation while distinguishing visual opacity from acoustic attenuation: porous materials may appear visually opaque yet weakly attenuate sound, whereas solid materials produce substantially greater attenuation.

\subsection{Rendering a Moving Source}
\label{sec:audio}

The source follows a smooth spline through specified waypoints and emits an arbitrary audio signal (e.g., bird song). The listener is either stationary or moves with the source in the FPV configuration. For the direct and ground-reflected paths, the renderer computes propagation delays from the source position at emission time and applies them through variable delay lines, naturally reproducing the Doppler effect. Each octave band accounts for distance-dependent geometric spreading, atmospheric absorption~\cite{iso9613part1}, and insertion loss. The reflected path additionally incorporates the reflection coefficient of a porous ground surface (e.g., grass), with interference between the paths producing ground-reflection notches. A spherical head model~\cite{brown1998structural} accounts for interaural time and level differences.

For observer-view video, a 3DGS rasterizer composites the source avatar into the scene along the audio trajectory. The shared trajectory and timeline synchronize visual and acoustic occlusions without manual alignment. The ablations and most baselines in \cref{sec:eval} are implemented by toggling renderer components.

\subsection{System Design Decisions}
\label{sec:design}

For system design, five decisions govern the balance between geometric consistency, acoustic plausibility, and rendering efficiency:

\begin{itemize}
\setlength{\itemsep}{1pt}
\setlength{\parskip}{0pt}

  \item \emph{Shared visual and acoustic geometry:}
  Reusing the rendering splats avoids a separate surface representation that could incorrectly classify porous structures, such as foliage, as solid barriers. However, acoustic accuracy still remains dependent on reconstruction quality.

  \item \emph{Diffuse--solid classification:}
  Density-based classification distinguishes porous structures from solid surfaces without material annotations, at the cost of selecting a density threshold.

    \item \emph{Rendering-consistent queries:}
    Evaluating splats through the 3DGS compositing process preserves consistency with visual rendering, but approximates optical rather than acoustic transmission.

  \item \emph{Visual-only completion:}
  Synthetic geometry fills the rendered view without introducing unsupported acoustic occlusion or reflections. Consequently, uncaptured directions contain no modeled acoustic occluders.

  \item \emph{Two-path propagation:}
  Limiting propagation to direct sound and ground reflection keeps rendering efficient but excludes higher-order reflections and complex multipath effects, such as multiple reflections in enclosed environments.
\end{itemize}

The system components communicate through standard file formats, allowing new sound sources, trajectories, and listener configurations to be rendered without repeating scene reconstruction. This modular design also allows individual components to be replaced independently.

\section{Experimental Evaluation}
\label{sec:eval}

We present a pilot evaluation of geometry-aware spatial audio rendered from reconstructed Gaussian scenes. Rather than establishing perceptual equivalence with real acoustic environments, the evaluation assesses technical feasibility and internal consistency across four aspects: (1) accuracy of individual rendering components against analytical references in a synthetic scene; (2) the effects of alternative splat interpretations and design choices under identical inputs; (3) visual--acoustic occlusion consistency in a phone-captured scene; and (4) computational efficiency. 

\subsection{Experimental Setup}
\label{sec:setup}

\begin{figure}[t]
\centering
\includegraphics[width=0.7\linewidth]{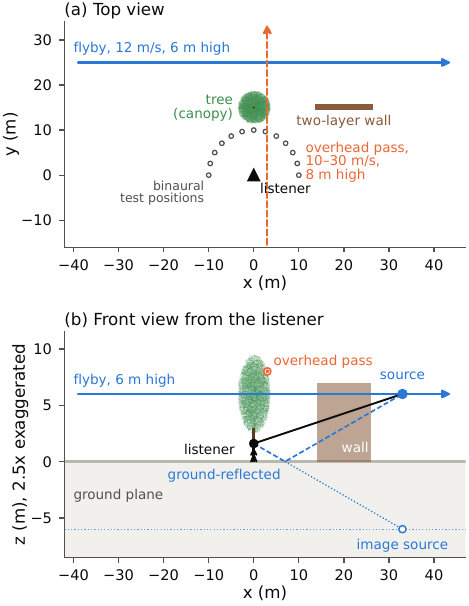}
\caption{Synthetic scene. (a)~Top view showing the tree, two-layer wall, static listener, flyby behind both obstacles, overhead Doppler pass, and binaural test positions 10~m away at azimuths from $-90^\circ$ to $90^\circ$. (b)~Side view showing the direct path to a source behind the canopy and the ground-reflected path constructed using the image-source method.}
\label{fig:synthscene}
\end{figure}

The evaluation uses two scenes.
The \emph{synthetic scene} consists of 52,512 splats forming a ground plane, a tree with a semi-transparent canopy, and a two-layer wall. It provides analytical references for Doppler shifts, ground reflections, binaural cues, and insertion loss. Source speeds range from 10--30~m/s (Fig.~\ref{fig:synthscene}).

\begin{figure}[t]
\centering
\includegraphics[width=\columnwidth]{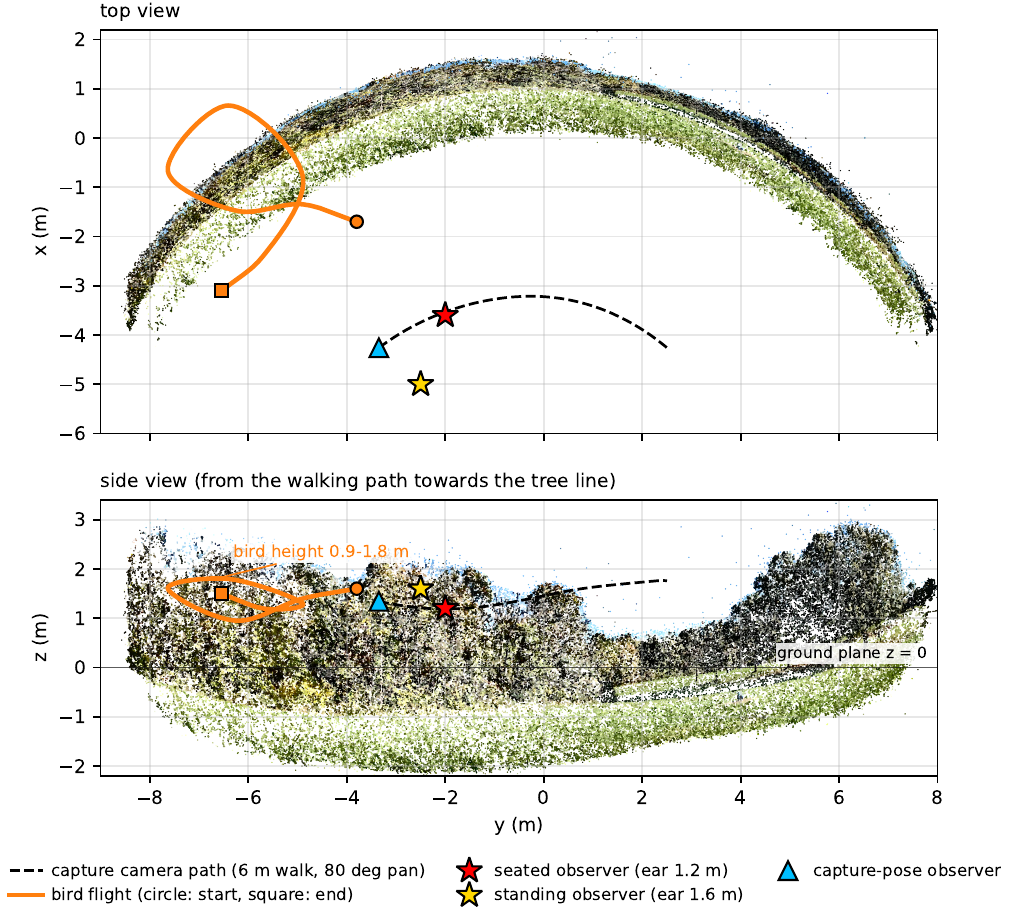}
\caption{Park scene. Top and side views, showing aligned Gaussians, capture path, source trajectory, and three observers. The source passes in front of and behind the tree line at 0.9--1.8~m above ground.}
\label{fig:park}
\end{figure}

The \emph{park scene} is reconstructed from a short handheld phone video of a lawn bordered by tree lines (\cref{fig:park}). The capture covers only 11\% of the viewing sphere and provides limited parallax, resulting in a thin-shell reconstruction of the lawn, trees, and sky  (1.5M splats, 2.1M after completion). This makes the scene challenging for both visual completion and acoustic geometry estimation. A bird follows a trajectory at speeds of up to 3.5~m/s, flying in front of, behind, and subsequently re-emerging from the tree line. Its sound is rendered for three observers located 2.6--7~m from the source: a seated observer on the camera path, a standing observer about 1.0~m beside it, and an observer at the initial camera capture pose.

Camera height, source waypoints, and observer positions are specified through configuration. All subsequent stages, including reconstruction, metric scaling, acoustic geometry extraction, trajectory generation, and rendering, execute automatically (\cref{fig:teaser,fig:walkthrough,fig:frames}). Quantitative measurements and audio rendering use the captured splats and gravity-aligned ground plane, whereas video rendering uses the completed scene.

%%%------------------------------------
\begin{table}[b]
\centering\footnotesize
\caption{Component validation on the synthetic scene.}
\label{tab:synthetic}
\setlength{\tabcolsep}{3pt}
\begin{tabular}{@{}llcc@{}}
\toprule
Quantity & Unit & \method{} & Object-based$^\ast$ \\
\midrule
Doppler error, 10/20/30~m/s (median) & cents & 0.06/0.10/0.10 & 47/92/136 \\
Notch spacing error (median) & \% & 3.4 & -- \\
ITD error vs.\ Woodworth (max.) & $\mu$s & 11.1 & -- \\
\bottomrule
\end{tabular}
\par\smallskip\parbox{\linewidth}{\footnotesize $^\ast$Object-based audio lacks Doppler shift and ground reflections, resulting in the full shift as its error and ground reflections having no notches; its Interaural Time Difference (ITD) is spatializer-dependent and thus not compared.}
\end{table}
%%%------------------------------------

\subsection{Component Validation}
\label{sec:analytic}

In the synthetic scene, all audio components closely match their analytical references (\cref{tab:synthetic}). The Doppler shift produced by the variable delay line agrees with the moving-source formula to within a fraction of a cent (1/100 of a semitone). Ground-reflection notch spacing deviates from the prediction based on path-length difference by a median of 3.4\%. The Interaural Time Difference (ITD) agrees with Woodworth's formula~\cite{woodworth1954experimental} to within 11.1~$\mu$s, approximately half the 20.8~$\mu$s sample period at 48~kHz and is primarily due to rounding the interaural delay to whole samples. These results confirm that the three principal spatial audio cues are implemented consistently with their respective analytical models.

A separate experiment assesses the ability of the Gaussian representation to distinguish acoustically porous structures from solid obstacles. As shown in \cref{fig:synthil}, the visually opaque canopy produces only 0.5–1.4~dB of attenuation, whereas the wall produces approximately 20~dB of attenuation, with the characteristic low-pass response of a solid barrier. These results demonstrate that density-based classification captures acoustic differences between porous and solid structures, even when their visual opacity is comparable.

%%%%%%%%%%%%%%%%%%%%%%%%%%%%%%%%%%%%%
%%%%%%%%%%%%%%%%%%%%%%%%%%%%%%%%%%%%%

%%%%%%%%%%%%%%%%%%%%%%%%%%%%%%%%%%%%%%%
%%%%%%%%%%%%%%%%%%%%%%%%%%%%%%%%%%%%%%%

\subsection{Baselines and Ablations}
\label{sec:baselines}

All configurations are evaluated using the same video, source trajectory, audio signal, and listener setup. The evaluation includes the full system, component ablations that independently disable occlusion, ground reflection, or Doppler shift, and four alternative acoustic representations (\cref{tab:baselines}). These alternatives are: (1) \emph{object-based spatialization}, following the source-placement approaches of~\cite{yoshida2026scene2sound,jin2026sonoworld}; (2) \emph{a shoebox-room model}, following~\cite{xie2026sonic4d}; (3) \emph{a mesh-like surface} obtained by thresholding splat density at 50\% opacity to produce a binary surface, serving as a simplified mesh-based acoustic baseline inspired by~\cite{liang2025piavas}; and (4) \emph{a volumetric baseline} that integrates the Gaussian splats along the ray as a continuous medium.

\subsubsection{Component ablations} 
\begin{figure}[t]
\centering
\includegraphics[width=0.8\linewidth]{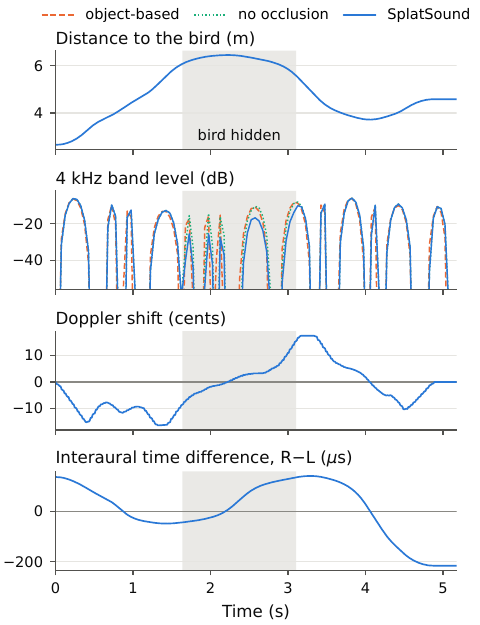}
\caption{Audio signal at the seated observer. From top to bottom: source--listener distance; 4~kHz sound level for object-based spatialization, the no-occlusion ablation, and \method{}; Doppler shift; and Interaural Time Difference (ITD). Gray shading marks intervals in which \method{} attenuates the signal by more than 3~dB at 4~kHz.}
\label{fig:timeline}
\end{figure}

The component ablations isolate the contributions of the three principal acoustic effects. When the bird is occluded, \method{} reduces its 4~kHz sound level by an average of 6.6~dB relative to object-based spatialization, while changing the visible bird's level by only 0.3~dB (\cref{tab:baselines,fig:timeline}). Without occlusion, the hidden bird remains at full volume, creating an audio-visual mismatch. Disabling the variable delay eliminates the Doppler shift and disabling ground reflection removes the spectral notches without affecting Doppler (\cref{tab:synthetic,fig:timeline}). These results demonstrate the individual contributions of three  components.

%%%%%%%%%%%%%%%%%%%%%%%%%%%%%%%%%%%%%
\begin{figure}[t]
\centering
\includegraphics[width=0.78\linewidth]{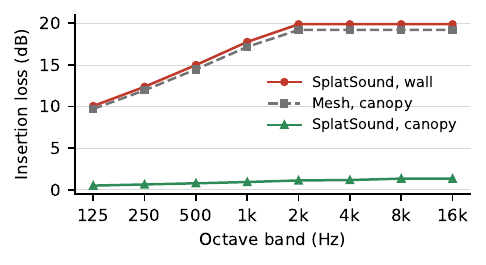}
\caption{Insertion loss across octave bands: 0.5--1.4~dB through the canopy versus up to 20~dB through the wall. The mesh treats the canopy as solid.}
\label{fig:synthil}
\end{figure}
%%%%%%%%%%%%%%%%%%%%%%%%%%%%%%%%%%%%%

\subsubsection{Alternative Gaussian interpretations}
The effect of different interpretations of the Gaussian representation on acoustic occlusion is evaluated using 98 source--listener rays in the park scene, from the bird's center every 0.1~s to the seated and standing observers, i.e., the time samples of the audio-visual test (\cref{sec:avcons}) but without rendering an image. Ray tracing of all splats, following the camera compositing procedure of 3DGS~\cite{moenne2024gaussianraytracing}, serves as the reference. The volumetric baseline correctly classifies 97 of 98 rays, while the camera-consistent query achieves 96 of 98, indicating comparable occlusion decisions. However, similar visibility classifications do not necessarily yield similar acoustic attenuation. For the hidden bird, the volumetric baseline produces 12.5~dB of attenuation, compared with 6.6~dB for \method{} and 20.2~dB for the mesh-based alternative (\cref{tab:baselines}).

The synthetic scene further illustrates the limitations of the mesh-like baseline (\cref{fig:synthil}). It treats the visually opaque canopy as a solid acoustic barrier, producing attenuation comparable to that of the wall. In contrast, \method{} preserves the canopy's acoustic permeability, resulting in only 0.5--1.4~dB of attenuation. This indicates the importance of preserving volumetric density to distinguish acoustically porous structures from solid obstacles.

\subsection{Audio-Visual Consistency}
\label{sec:avcons}

At 0.1~s intervals along the source trajectory, the scene is rasterized with the bird avatar from each observer's viewpoint, and visual and acoustic visibility are evaluated independently. The bird is classified as visually occluded when less than half of its avatar remains visible, and as acoustically occluded when its attenuation at 4~kHz exceeds 3~dB. These thresholds provide operational definitions of measurable effects rather than perceptual criteria. The resulting metric therefore quantifies threshold-based audio-visual agreement, not acoustic correctness.

Visual and acoustic occlusion are considered to agree when the bird is either occluded or not occluded in both modalities. Using a 3~dB insertion loss threshold to define acoustic occlusion, visual and acoustic occlusion agree in 46 of 49 frames for each of the seated and standing observers (92 of 98 combined, 93.9\%), with the same agreement for the initial capture-pose observer (46/49). The few disagreements occur near occlusion transitions, where the bird becomes visually occluded before its insertion loss exceeds the threshold. 

\begin{figure}[t]
\centering
\includegraphics[width=0.95\linewidth]{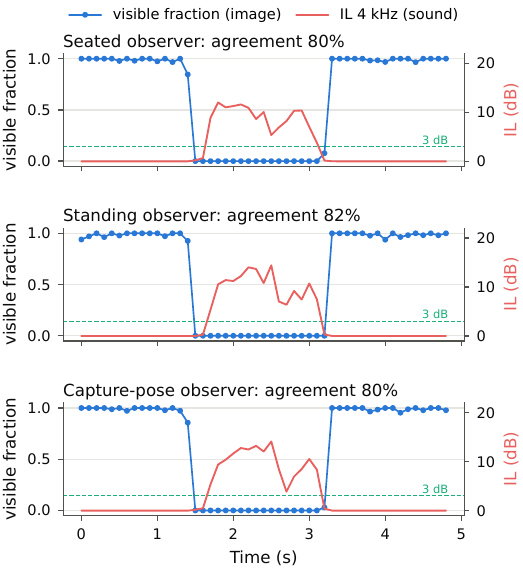}
\caption{Audio-visual consistency: visible fraction of the source avatar (blue, left axis) and 4~kHz insertion loss (red, right axis), sampled every 0.1~s, for the seated, standing, and capture-pose observers (top to bottom).}
\label{fig:avcons}
\end{figure}

Although visual and acoustic occlusion are generally synchronized, limited scene coverage results in a thin, partially transparent reconstruction of the tree line, yielding an attenuation of approximately 9~dB on average under full visual occlusion, compared with approximately 20~dB for a solid barrier. Raising the acoustic occlusion threshold to 10~dB reduces agreement to 79 of 98 frames (80.6\%) for the seated and standing observers (\cref{fig:avcons}). This reduction reflects insufficient attenuation due to incomplete scene reconstruction rather than a lack of temporal synchronization between visual and acoustic occlusion.

\emph{Influence of Gaussian interpretation.}
The volumetric and mesh-like baselines achieve similar visual--acoustic occlusion agreement to \method{}, suggesting that occlusion timing is largely determined by the splat distribution. However, both produce stronger attenuation, highlighting that visual opacity does not necessarily correspond to acoustic attenuation.

%%%%%%%%%%%%%%%%%%%%%%%%%%%%%%%%%%%%%%%%%%%

%%%------------------------------------------
%%% Baselines and ablations on the park scene
%%%------------------------------------------

\begin{table}[t]
\centering\footnotesize
\caption{Baselines and ablations on the park scene.}
\label{tab:baselines}
\setlength{\tabcolsep}{3pt}
\begin{tabular}{@{}lcc@{}}
\toprule
Method & Occluded & Visible \\
\midrule
Object-based audio~\cite{yoshida2026scene2sound,jin2026sonoworld} & 0.0 & 0.0 \\
Shoebox~\cite{xie2026sonic4d} & $+7.4$ & $+7.8$ \\
Volumetric baseline & $-12.5$ & $+0.2$ \\
Mesh from splats & $-20.2$ & $+0.1$ \\
\midrule
\method{} w/o occlusion & $-0.2$ & $+0.4$ \\
\method{} & $-6.6$ & $+0.3$ \\
\bottomrule
\end{tabular}
\par\smallskip\parbox{\linewidth}{\footnotesize 4~kHz level relative to object-based audio (dB; negative: quieter), energy-averaged over the intervals in which the 4~kHz loss of \method{} is above or below 3~dB; seated observer.}
\end{table}

%%%------------------------------------------

%%%%%%%%%%%%%%%%%%%%%%%%%%%%%%%%%%%%%%%%%%%

%%%----------------------------------
\begin{table}[!h]
\centering\footnotesize
\caption{Runtime on the park scene}
\label{tab:stages}
\setlength{\tabcolsep}{3pt}
\begin{tabular}{@{}lr@{}}
\toprule
Stage  & Time \\
\midrule
Scene construction, once per scene (SfM, 3DGS, alignment) & 46~min \\
Flight specification (acoustic geometry, planning) & 18~s \\
Audio rendering (4.9~s flight) & 4.2~s \\
Video rendering (FPV, 146 frames at $960\times540$) & 390~s \\
\bottomrule
\end{tabular}
\par\smallskip\parbox{\linewidth}{\footnotesize \centering *\textit{Intel Core Ultra~7 155H laptop CPU}}
\end{table}
%%%----------------------------------

\subsection{Computational Efficiency}
\label{app:runtime}
\Cref{tab:stages} reports the runtime of the three stages described in \cref{sec:arch} for the park scene. Most computation occurs during one-time scene construction. Subsequent changes to the source trajectory, audio signal, or listener require only trajectory specification and audio rendering, taking less than 30~s combined. Video rendering remains an offline step due to the CPU-based rasterizer in this pilot study, although GPU-based 3DGS rasterizers support real-time rendering~\cite{kerbl2023gaussian}.

%%%%%%%%%%%%%%%%%%%%%%%%%%%%%%%%%%%%%
%%%%%%%%%%%%%%%%%%%%%%%%%%%%%%%%%%%%%

%%%%%%%%%%%%%%%%%%%%%%%%%%%%%%%%%%%%%%%%
%%%%%%%%%%%%%%%%%%%%%%%%%%%%%%%%%%%%%%%
\section{Discussion and Limitations}
\label{sec:discussion}

The results demonstrate the feasibility of reusing Gaussian splats as acoustic geometry for spatial audio rendering. Density-based classification distinguishes porous structures from solid barriers, highlighting that visual opacity does not necessarily imply acoustic occlusion. Combined with camera-consistent compositing, it provides a practical means of estimating acoustic attenuation without separate geometry or manual material annotations.

\method{} targets plausible, geometry-aware spatial audio rather than general-purpose acoustic simulation. Its empirical attenuation model considers only direct and ground-reflected paths, while the spherical-head model omits pinna-related cues. Consequently, audio-visual consistency with the reconstructed scene does not guarantee acoustic fidelity to the physical environment. The approach is best suited to open environments and captures with sufficient parallax and viewpoint coverage. Limited coverage can produce thin-shell reconstructions and insufficient attenuation, while density-based classification may mistake dense foliage for solid matter or fail to identify visually transparent acoustic barriers. Indoor environments additionally require modeling reverberation and higher-order reflections.

The system supports arbitrary audio signals and source trajectories, including drones, vehicles, and people, and is compatible with different SfM and 3DGS pipelines that produce suitable Gaussian representations. Its modular, file-based architecture also facilitates GPU-based rendering. Evaluation, however, remains limited to one synthetic and one captured scene, without measured acoustic responses or perceptual studies. These, together with more comprehensive propagation models and real-time video rendering, provide important directions for future work.

\section{Conclusion}
\label{sec:conclusion}

This work presents \method{}, an automated video-to-audio-visual system that transforms a single video of a static scene into synchronized first-person and observer-view videos with binaural audio for a moving source, without scene-specific audio recordings or manual acoustic modeling. By deriving acoustic geometry directly from the Gaussians used for visual rendering, the system maintains visual--acoustic occlusion consistency while distinguishing porous materials from solid obstacles. In the synthetic scene, this yields approximately 1~dB of attenuation through a visually opaque canopy and 20~dB through a solid wall. In the captured park scene, visual and acoustic occlusion agree in 92 of 98 frames, and audio for a new source trajectory renders in seconds on a laptop CPU. These results demonstrate the feasibility of deriving geometry-aware spatial audio directly from reconstructed Gaussian scenes.

Future work includes improving scene coverage through full 360$^\circ$ captures, conducting perceptual evaluations against object-based audio, extending propagation to indoor environments with wall and ceiling reflections and reverberation, and accelerating video rendering through GPU implementation.

\bibliographystyle{IEEEtran}
\bibliography{main}

\end{document}